%% file: main.tex
\documentclass[11pt]{article}
\input{preamble}

\title{Preserving Classifiers Across Encoder Updates Without Labels}
\author{%
  \text{Rahath Malladi}\thanks{Corresponding author: Rahath Malladi -\space
    \href{mailto:ramalladi@ucsd.edu}{ramalladi@ucsd.edu}.}
  \quad \text{Rajesh K. Gupta}\quad \text{Tauhidur Rahman}\\[4pt]
  \normalsize University of California, San Diego
}
\date{}
\hypersetup{
  pdftitle={Preserving Classifiers Across Encoder Updates Without Labels},
  pdfauthor={Rahath Malladi, Rajesh K. Gupta, Tauhidur Rahman}
}

\begin{document}
\maketitle
\suppressfloats[t]

\input{body}

\begingroup
\small
\setlength{\bibsep}{4pt plus 1pt minus 1pt}
\interlinepenalty=1500
\bibliographystyle{plainnat}
\bibliography{references}
\endgroup

\clearpage
\appendix
\phantomsection\label{app:start}
\begin{center}
{\Large\bfseries Appendix}
\end{center}
\input{appendix}

\end{document}

%% file: preamble.tex
\usepackage[T1]{fontenc}
\usepackage[utf8]{inputenc}
\usepackage{amsmath,amsthm,mathtools}  
\usepackage{newtxtext}
\usepackage[varvw]{newtxmath}
\usepackage[letterpaper,margin=1in]{geometry}
\usepackage{microtype}
\usepackage{graphicx}
\usepackage{booktabs,array,tabularx,multirow}
\usepackage[table]{xcolor}
\usepackage[numbers,sort&compress]{natbib}
\usepackage{caption}
\usepackage{subcaption}
\usepackage{enumitem}
\setlist{itemsep=2pt,topsep=3pt}
\usepackage{tikz}
\usetikzlibrary{arrows.meta,positioning,calc,fit,backgrounds,shapes.geometric}
\usepackage[hidelinks,pdfusetitle]{hyperref}
\usepackage[capitalise,noabbrev]{cleveref}

\definecolor{cIndigo}{HTML}{2E3192}
\definecolor{cGreen}{HTML}{8AC640}
\definecolor{cAmber}{HTML}{F8A21B}
\definecolor{cPink}{HTML}{EC2A69}
\definecolor{cTeal}{HTML}{00AFC8}
\definecolor{cBlue}{HTML}{4C8EDA}

\theoremstyle{plain}
\newtheorem{theorem}{Theorem}
\newtheorem{proposition}[theorem]{Proposition}
\newtheorem{corollary}[theorem]{Corollary}

\theoremstyle{definition}

\theoremstyle{remark}

\newcommand{\R}{\mathbb{R}}
\newcommand{\E}{\mathbb{E}}
\newcommand{\col}{\operatorname{col}}
\newcommand{\row}{\operatorname{row}}
\newcommand{\tr}{\operatorname{tr}}
\newcommand{\Acc}{\operatorname{Acc}}
\newcommand{\Agr}{\operatorname{Agr}}
\DeclareMathOperator*{\argmax}{arg\,max}
\DeclareMathOperator*{\argmin}{arg\,min}

\makeatletter
\renewcommand{\@maketitle}{%
  \begingroup
  \centering
  {\LARGE\bfseries\@title\par}
  \vskip 6pt
  {\large\begin{tabular}[t]{@{}c@{}}\@author\end{tabular}\par}
  \endgroup
  \vskip 8pt
}
\renewcommand\section{\@startsection{section}{1}{\z@}%
  {-2.5ex plus -.7ex minus -.2ex}{1.2ex plus .2ex}%
  {\normalfont\large\bfseries}}
\renewcommand\subsection{\@startsection{subsection}{2}{\z@}%
  {-2ex plus -.5ex minus -.2ex}{.9ex plus .2ex}%
  {\normalfont\normalsize\bfseries}}
\renewcommand\paragraph{\@startsection{paragraph}{4}{\z@}%
  {1.25ex plus .4ex minus .2ex}{-.8em}%
  {\normalfont\normalsize\bfseries}}
\makeatother
\renewenvironment{abstract}{%
  \par\noindent\textbf{\abstractname}\par\nobreak\vskip 3pt
  \small\noindent\ignorespaces
}{\par\vskip 5pt}

\input{numbers}

%% file: numbers.tex
\providecommand{\MISSING}[1]{\textbf{??}}

\newcommand{\natEndAuroc}{0.883}

\newcommand{\blLeverage}{0.435}

\newcommand{\alSpearman}{0.976}

\newcommand{\alErrZero}{0.030}
\newcommand{\alErrOne}{1.019}

\newcommand{\jtEstimate}{0.0573}
\newcommand{\jtLo}{0.0294}
\newcommand{\jtHi}{0.0832}

\newcommand{\nlFullMat}{7}
\newcommand{\nlFullN}{336}
\newcommand{\nlFullGain}{0.001}

\newcommand{\lgDirN}{6}
\newcommand{\lgDirPass}{5}

\newcommand{\rbN}{168}
\newcommand{\rbThresh}{0.01}

\newcommand{\rbFailN}{141}

\newcommand{\lbN}{276}

\newcommand{\cxEndpointSpread}{1.047}
\newcommand{\cxCapacitySpread}{0.072}

%% file: body.tex
\begin{abstract}
An encoder update can invalidate a classifier whose original labels are unavailable for refitting. We study how to transport a linear classifier to a fixed replacement encoder using unlabeled inputs embedded by both encoders. For a linear update on the span of the original paired embeddings, the stored scores are recoverable exactly when they are constant along the directions the update collapses. On the main vision benchmarks, direct score regression improves mean accuracy over Procrustes transport by $\jtEstimate$ (95\% interval $[\jtLo,\jtHi]$). It gives the same classifier as backward ridge composition under matched centering, offsets and effective penalties. Kernel regression improves accuracy further at the cost of retaining the paired embeddings. A shift in the distribution of fitting pairs can reduce accuracy even when the stored scores on those pairs are well represented. On the deployment distribution, disagreement between the fixed classifiers bounds the magnitude of the accuracy change. Its sign generally depends on the labels where the classifiers disagree.
\end{abstract}

\section{Introduction}\label{sec:intro}

\begin{figure}[tp]
\centering
\input{figures/f1_concept.tex}
\caption{Classifier transport across an encoder update. \textbf{(a)} The original classifier is fitted to labeled embeddings. \textbf{(b)} Both encoders process the same unlabeled inputs. The transported classifier is fitted to the stored scores using the replacement embeddings. \textbf{(c)} Only the replacement encoder and transported classifier are used for prediction.}\label{fig:concept}
\end{figure}
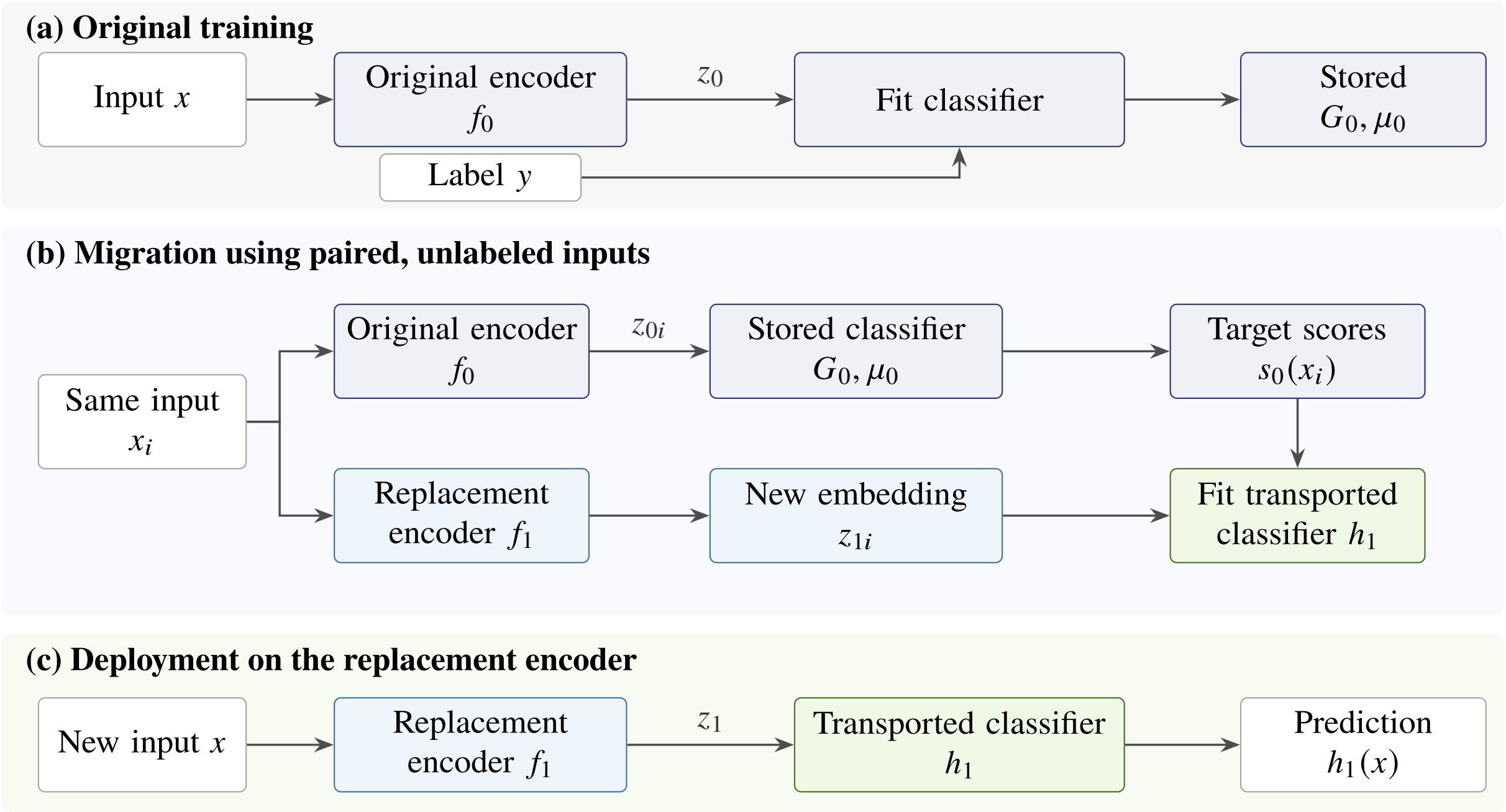

An embedding model and the classifiers that depend on it can change on different schedules. A replacement encoder may express the relevant information in coordinates that the original classifier cannot use \citep{hu2022,openai2026deprecations,google2026vertex,google2026gemini}. Refitting requires labels, which may no longer be accessible or may be costly to acquire again \citep{liang2020shot,gdpr2016,bourtoule2021unlearning}. If both encoders are available during the transition, they can embed the same unlabeled inputs. These pairs provide a way to adapt the stored classifier before deployment on the replacement alone (\cref{fig:concept}).

Reproducing the stored scores requires preserving the information the classifier uses. Two original embeddings that map to the same replacement embedding must have the same stored scores for exact transport. For a linear update, this condition is sufficient on the span covered by the pairs. A fully identified update can collapse a direction the classifier uses. Conversely, the pairs can determine the transported scores on their span even when the update outside it is unknown.

We compare score regression and alignment-based transport by accuracy and by agreement with the stored classifier. Refitting with the same number of labeled inputs provides a supervised reference. We then vary the distribution of the fitting pairs and ask what predictions on unlabeled deployment inputs reveal about the change in accuracy.

\section{Problem setting}\label{sec:setting}

Let $f_0$ and $f_1$ be the original and replacement encoders, with embeddings $z_0=f_0(x)\in\R^{d_0}$ and $z_1=f_1(x)\in\R^{d_1}$ for an input $x$. Both encoders and the stored classifier are fixed. The classifier has a weight matrix $G_0\in\R^{d_0\times k}$ for $k$ classes and a training mean $\mu_0$. Its score vector is $s_0(x)=G_0^\top(z_0-\mu_0)$ and its prediction is $h_0(x)=\argmax_c s_{0,c}(x)$ under a fixed tie-breaking rule. Transport has access to $G_0$, $\mu_0$ and paired embeddings of $n$ unlabeled inputs. At deployment, the transported classifier takes only embeddings from $f_1$.

Let the matrices $Z_0$ and $Z_1$ contain the paired embeddings as rows, with respective means $m_0,m_1$ and centered matrices $X_0,X_1$. A linear transported classifier has scores
\[
s_1(x)=G_1^\top(z_1-m_1)+b,\qquad b=G_0^\top(m_0-\mu_0),
\]
with $G_1\in\R^{d_1\times k}$ and prediction $h_1$. The offset restores the stored classifier's score origin, since $s_0(x)=G_0^\top(z_0-m_0)+b$. In general the offset varies by class and affects the prediction.

\begin{samepage}
Let $P$ be the joint deployment distribution of inputs and labels and $P_X$ its input marginal. We measure decision agreement $\Agr(h_1)=\Pr_{x\sim P_X}[h_1(x)=h_0(x)]$ and accuracy $\Acc(h_j)=\Pr_{(x,y)\sim P}[h_j(x)=y]$. Agreement can be estimated without task labels. We compare both measures with those of a supervised refit at matched sample counts.
\par
\end{samepage}

\section{Exact score preservation}\label{sec:exact}

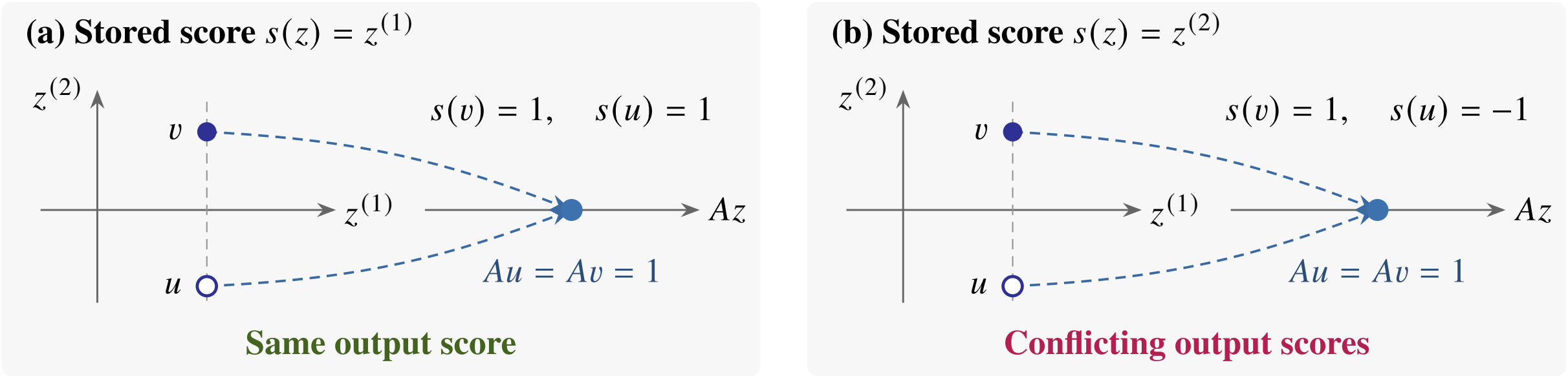
\begin{figure}[!tbp]
\centering
\input{figures/score_geometry.tex}
\caption{The projection $A(z)=z^{(1)}$ collapses the vertical direction and maps $u=(1,-1)$ and $v=(1,1)$ to the same point. \textbf{(a)} The stored score reads the retained coordinate. \textbf{(b)} It reads the collapsed coordinate, so the same output would require two scores. A full paired span identifies the map in (b) despite the loss of the scores.}\label{fig:geometry}
\end{figure}

Exact preservation requires the stored scores to coincide wherever original embeddings share a replacement embedding (\cref{fig:geometry}). To state the resulting linear criterion, write $S=\row(X_0)\subseteq\R^{d_0}$ for the span of the centered original pairs. Assume the update acts on $S$ as $z\mapsto Az$ for $A\in\R^{d_1\times d_0}$, so $X_1=X_0A^\top$. Centering also gives this form for an affine update on the corresponding affine span. Both score functions can use the same offset $b$.

\begin{samepage}
\begin{theorem}[Exact score preservation on the paired span]\label{thm:factor}
Assume $X_1=X_0A^\top$ and $S=\row(X_0)$. The following are equivalent.
\begin{enumerate}[label=(\roman*),leftmargin=*]
\item Some $G_1\in\R^{d_1\times k}$ satisfies $G_1^\top Az=G_0^\top z$ for every $z\in S$.
\item $\ker(A|_S)\subseteq\ker(G_0^\top|_S)$.
\item $G_0^\top$ is constant on each set of points in $S$ that $A$ maps to a common output.
\item $\col(X_0G_0)\subseteq\col(X_1)$.
\end{enumerate}
\end{theorem}
\end{samepage}

The first three conditions express factorization through the kernel of the update on $S$ \citep{halmos1958finite}. The last is the solvability condition for the linear system $X_1G_1=X_0G_0$ \citep{benisrael2003generalized}. \Cref{app:proofs} gives the proof and characterizes the fitted scores on $A(S)$. Centered original embeddings at deployment can lie outside $S$. For inputs where scores coincide, fixed tie-breaking makes the decisions coincide. Adding the same scalar to every class score gives a simple case of decision agreement with unequal scores.

\subsection{Identifiability of the update}\label{sec:ident}

The paired examples determine the restriction of an unconstrained linear update to $S$. Any map of the form $A+H(I-P_S)$ produces the same paired embeddings, where $P_S$ is the orthogonal projector onto $S$ and $H$ is arbitrary. Consequently the restriction to a deployment subspace $T$ is identified exactly when $T\subseteq S$ (\cref{prop:rect}). Exact score preservation is a separate property of the update and $G_0$. If the update discards one direction from a fully observed space, the map is identified but scores that depend on that direction cannot be preserved. When the paired examples span only part of the space, scores can be preserved on their span without identifying the update elsewhere. The constructions in \cref{tab:witnesses} exhibit both cases and show that linear centered kernel alignment (CKA) \citep{kornblith2019similarity} can take the same value for updates with different effects on the classifier.

\subsection{Representability on paired embeddings}\label{sec:exact-natural}

The column-space condition in \cref{thm:factor} suggests a diagnostic based on the minimum attainable relative score error,
\[
\rho=\frac{\|(I-P_{\col(X_1)})X_0G_0\|_F}{\|X_0G_0\|_F},
\qquad \rho=0\ \text{if } X_0G_0=0.
\]

The projection $P_{\col(X_1)}$ acts in $\R^n$ and $\|\cdot\|_F$ is the Frobenius norm. If $X_1$ has full centered row rank $n-1$, its columns span every centered score vector and $\rho$ vanishes for every stored classifier. The condition $n-1\leq d_1$ permits full centered row rank, and rank-deficient features are still possible. The residual measures score representability on the observed pairs. Deployment performance also depends on the distribution of new inputs.

\section{Transport estimators}\label{sec:estimators}

\paragraph{Direct score regression.} The direct estimator fits the centered stored scores on the centered new embeddings using a ridge penalty $\gamma>0$.
\begin{equation}\label{eq:direct}
\begin{aligned}
\widehat G_{\mathrm{dir}}
  &=\argmin_{G\in\R^{d_1\times k}}\bigl\{\|X_1G-X_0G_0\|_F^2+\gamma\|G\|_F^2\bigr\}\\
  &=(X_1^\top X_1+\gamma I_{d_1})^{-1}X_1^\top X_0G_0 ,
\end{aligned}
\end{equation}
The resulting affine classifier has a storage cost independent of the number of paired inputs. \Cref{app:risk} relates its score error to regularization and the geometry of the paired inputs.

\paragraph{Backward ridge composition.} A backward map predicts old embeddings from new ones and then applies the stored classifier.

\begin{samepage}
\begin{proposition}[Equivalence with backward ridge]\label{prop:backward}
For $\gamma>0$, let $\widehat B$ minimize $\|X_1B-X_0\|_F^2+\gamma\|B\|_F^2$. Then $\widehat B G_0=\widehat G_{\mathrm{dir}}$ for every $G_0$.
\end{proposition}
\end{samepage}

The identity follows by right-multiplying the solution for $\widehat B$ by $G_0$. The two prediction functions coincide when they use the same centering, effective penalty and offset. The evaluated methods use the same nominal grid. Their effective penalties can differ when $d_1>n$ (\cref{app:proofs}).

\paragraph{Orthogonal Procrustes transport.} For a thin singular value decomposition $X_1^\top X_0=UDV^\top$, the Procrustes alignment is the partial isometry $\widehat A=UV^\top$ \citep{schonemann1966procrustes}, with transported weights $(\widehat A^\top)^+G_0$.

\begin{proposition}[Transport through a partial isometry]\label{prop:procrustes}
If $\widehat A=UV^\top$ with $U^\top U=V^\top V=I_r$, then $(\widehat A^\top)^+=\widehat A$, and the transported weights are $G_1=\widehat A G_0$.
\end{proposition}

Every nonzero singular value of $\widehat A$ equals one, so Procrustes preserves lengths on the orthogonal complement of its kernel. When $X_1^\top X_0$ is rank deficient relative to $\min(d_0,d_1)$, the alignment can admit several equally good fits that produce different classifiers. Unconstrained forward fits, such as least squares and ridge, allow rescaling. Their pseudoinverses amplify weight components associated with small retained singular values. We also evaluate spectral truncation and Tikhonov damping of the inverse (\cref{app:routes}).

\paragraph{Nonlinear score regression.} Gaussian kernel ridge regression predicts the stored scores from the new embeddings. The fitted predictor evaluates a kernel against each retained replacement embedding. Its storage and score evaluation grow with the pair count. The nearest-neighbor estimator averages the stored scores of the nearest paired examples in the new space. Tunable label-free methods select their hyperparameters by reconstructing stored scores on a disjoint set of paired inputs.

\section{Experiments}\label{sec:results}

\subsection{Study design}

We evaluate directed encoder pairs on image classification datasets. The main evaluation uses self-supervised DINOv3 encoders and image--text encoders from the SigLIP, PE-Core, EVA-CLIP and CLIP ConvNeXt families. The first and second dataset groups share the same encoders. A separate evaluation uses different supervised and masked-image-modeling encoder families. \Cref{tab:encoders,tab:design} identify the model variants and dataset splits.

Each dataset is partitioned into disjoint subsets for labeled source training, paired fitting, paired selection and held-out testing. The source classifier is a one-versus-rest ridge classifier. Test labels are used to measure accuracy. The only method that uses labels from the paired fitting subset is the supervised refit. We specified direct score regression versus Procrustes transport as the primary comparison before evaluating the methods. Secondary comparisons are descriptive. To account for dependence between updates sharing encoders or datasets, we form intervals by resampling encoder identities across both roles and datasets as a crossed factor. \Cref{app:protocol,app:stats} describe the scoring convention and sensitivity analyses.

\subsection{Accuracy and decision agreement}\label{sec:main}

\begin{figure}[!htb]
\centering
\includegraphics[width=\linewidth]{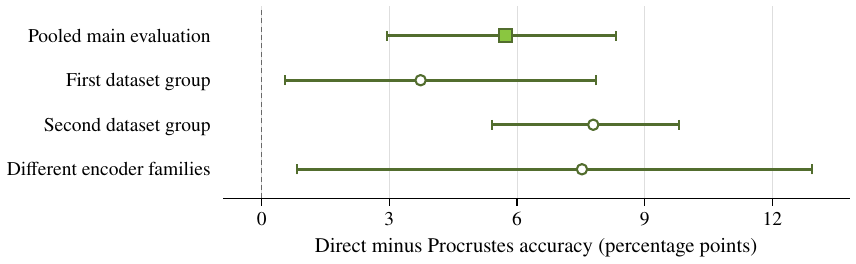}
\caption{Mean accuracy differences for direct regression versus Procrustes, using paired-mean scores. Bars show $95\%$ intervals accounting for shared encoders and datasets. The square marks the primary comparison. The first and second dataset groups share encoders.}\label{fig:effects}
\end{figure}

Direct score regression improves accuracy over Procrustes with paired-mean-centered scores (\cref{fig:effects,tab:contrasts}). It improves both accuracy and agreement under deployment scoring (\cref{tab:routes}).

Restoring the offset changes the estimated accuracy difference and its interval little (\cref{fig:app-stats}). The difference is positive in both dataset groups and on every main dataset (\cref{fig:app-datasets}). Shuffling the correspondence between embeddings sharply reduces accuracy, showing that the fitted classifier depends on the pairing (\cref{fig:app-allroutes}).

\begin{table}[!htbp]
\centering
\caption{Mean accuracy and agreement on the main evaluation sets. Paired-mean accuracy uses paired centering without the class offset. Both deployment columns use the stored classifier as trained and restore its offset to transport. The supervised refit uses its own scores in both cases. Here $n$ is the number of fitting pairs.}\label{tab:routes}
\input{tab_routes}
\end{table}

Kernel regression attains the highest mean accuracy among the label-free estimators and gives the highest agreement in \cref{tab:routes}. Its additional storage grows with the number of paired examples.

The supervised refit attains higher mean accuracy than the transport methods at this budget but reproduces fewer of the stored decisions than kernel regression. Inversion of an unconstrained forward map performs worse than direct regression, including with truncation or damping (\cref{app:routes}).

\begin{figure}[!htb]
\centering
\includegraphics[width=\linewidth]{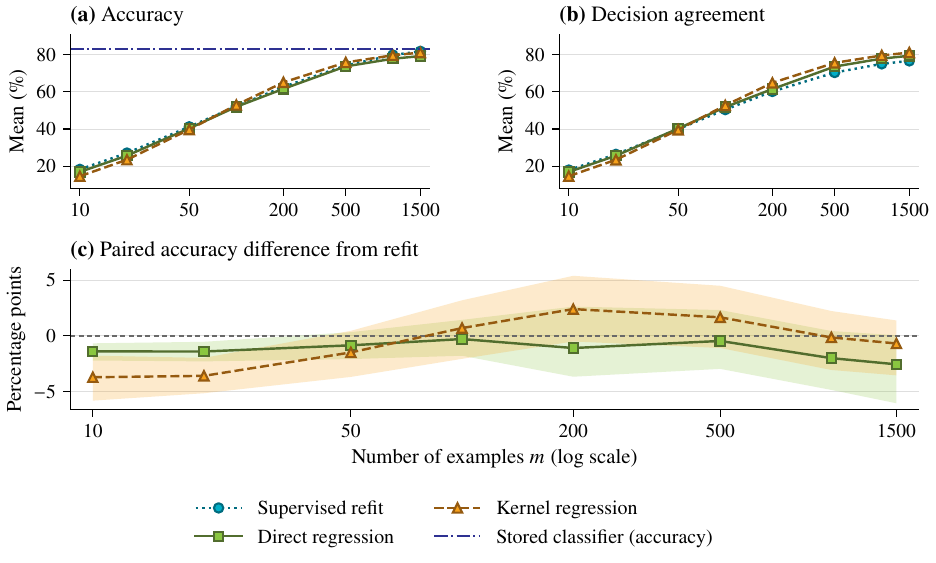}
\caption{Exploratory comparison at matched budgets on $\lbN$ updates with enough pairs for the full range. A refit uses $m$ labels and transport uses $m$ unlabeled pairs. \textbf{(a,b)} Accuracy and agreement use the same deployed prediction functions. The dash-dotted line is the stored accuracy. \textbf{(c)} Paired accuracy differences with $95\%$ bootstrap intervals and a dashed zero reference.}\label{fig:budget}
\end{figure}

\begin{samepage}
\subsection{Paired and labeled sample budgets}\label{sec:budget}

\Cref{fig:budget,tab:budget} compare transport and supervised refitting on the same nested input subsets. The refit is more accurate on average at small budgets. The estimates draw closer as the budget grows, and kernel transport has higher mean accuracy at some intermediate budgets. At larger budgets, both transport methods agree with the stored classifier more often than the refit does. An equivalence or noninferiority claim would require a prespecified margin.
\par
\end{samepage}

\subsection{Different encoder families and related updates}\label{sec:breadth}

The accuracy advantage of direct regression over Procrustes also appears with different encoder families (\cref{tab:contrasts}). The difference is small on STL-10, where the transported methods are near ceiling, and larger on SVHN (\cref{fig:app-datasets}). We also examine related updates involving model scale, continued training in a new domain, and fine-tuning. The mean difference favors direct regression in each lineage, with substantial variation among updates (\cref{tab:lineages}). Each lineage groups dependent observations.

\subsection{Representability across pair budgets}\label{sec:reprresults}

\begin{figure}[!tbp]
\centering
\includegraphics[width=\linewidth]{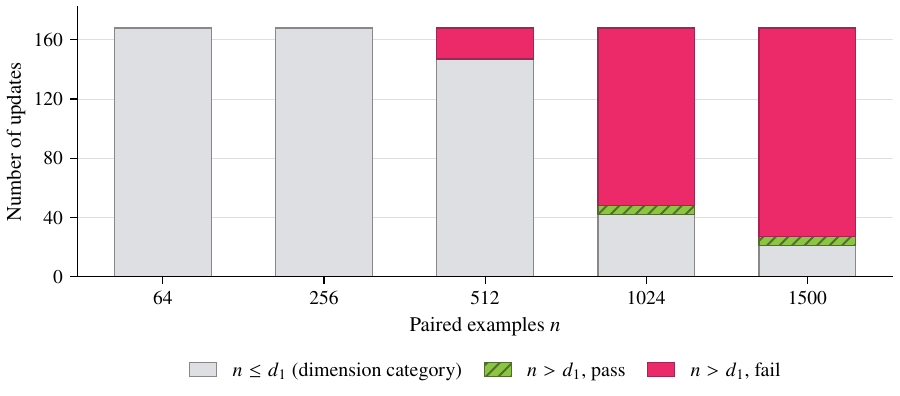}
\caption{Representability across pair budgets in the first dataset group. The gray segment groups updates by dimension ($n\leq d_1$). Green hatching marks passes above that cutoff at tolerance $\rho\leq\rbThresh$. \Cref{tab:exact} reports accuracy for the failures at the largest budget.}\label{fig:exact}
\end{figure}

\Cref{fig:exact} groups updates by the pair count relative to the replacement dimension. The dimension cutoff alone does not establish the centered rank. Above the cutoff, the only updates that pass are between variants with identical paired embeddings. At the largest budget, direct and kernel regression retain much of the refit's accuracy in the subset that exceeds both the cutoff and the residual tolerance (\cref{tab:exact}). A positive residual alone is therefore insufficient grounds for refitting.

\subsection{Shifts in the paired-input distribution}\label{sec:fail}

The main comparisons draw paired examples and evaluation inputs from the same dataset with the same sampling scheme. We hold the evaluation distribution and pair count fixed while changing the class frequencies, retaining only a subset of classes, or drawing pairs from another dataset. Accuracy falls even under a change confined to class frequencies. The representability residual varies little across the shift conditions (\cref{fig:shift,tab:shift}). A leverage-based diagnostic also provides little discrimination on different encoders (\cref{app:bounds}). Good reconstruction on the paired examples can therefore coexist with low accuracy on the deployment distribution.

\begin{figure}[!hb]
\centering
\includegraphics[width=\linewidth]{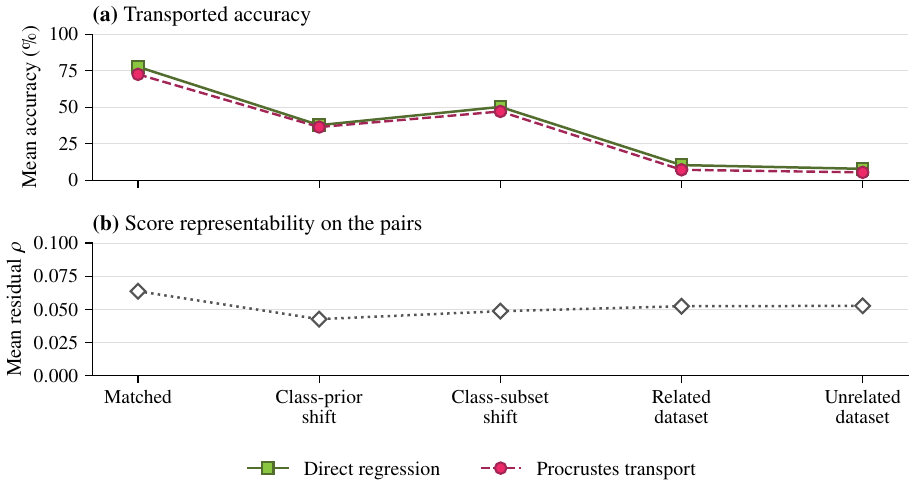}
\caption{Changing the distribution of the fitting pairs. \textbf{(a)} Mean accuracy on fixed evaluation inputs. \textbf{(b)} Mean score representability residual on the fitting pairs. Each condition uses the same updates and pair budget (\cref{tab:shift}).}\label{fig:shift}
\end{figure}

\subsection{Dependence on the stored classifier}\label{sec:mechanism}

In controlled linear updates, we vary how much classifier weight lies in the update's null space. The same paired embeddings then support classifiers with very different score errors. Global similarity, map fit, conditioning and pair count are constant within each construction. Increasing the weight in collapsed directions increases score error even at fixed target dimension (\cref{app:mechanism}). The constructions isolate the dependence on the stored classifier predicted by \cref{thm:factor}.

\begin{figure}[!hb]
\centering
\includegraphics[width=\linewidth]{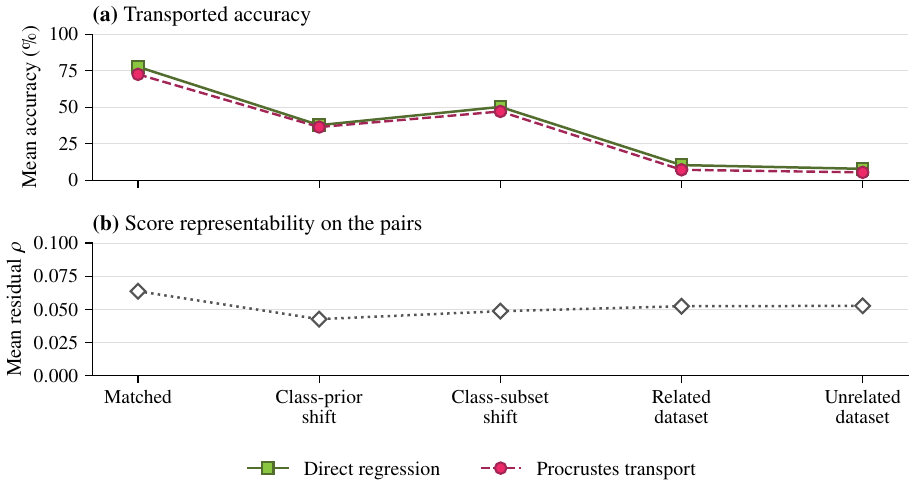}
\caption{Changing the distribution of the fitting pairs. \textbf{(a)} Mean accuracy on fixed evaluation inputs. \textbf{(b)} Mean score representability residual on the fitting pairs. Each condition uses the same updates and pair budget (\cref{tab:shift}).}\label{fig:shift}
\end{figure}

\section{Identifiability of transported accuracy}\label{sec:limits}

Suppose both classifiers can be evaluated on unlabeled inputs drawn from deployment. The resulting joint predictions determine disagreement but leave the label distribution unspecified.

\begin{samepage}
\begin{proposition}[Transported accuracy is not identifiable from unlabeled data]\label{prop:nonid}
Suppose there are at least three classes and that agreement and disagreement both have positive probability. There exist two joint distributions with the same input distribution, the same predictions for both classifiers, and the same stored accuracy, but different transported accuracies.
\end{proposition}
\end{samepage}

In the construction, changing the labels on the agreement set removes correct predictions from both classifiers. Changing labels on the disagreement set restores the stored classifier's accuracy while leaving the transported classifier's loss in place (\cref{app:proofs}).

\begin{corollary}[Disagreement bounds the change in accuracy]\label{cor:band}
For every label distribution, $|\Acc(h_1)-\Acc(h_0)|\leq\Pr[h_1(x)\neq h_0(x)]$, and the bound is attained by some label distribution.
\end{corollary}

The two fixed classifiers can differ in correctness only on disagreements. With an independent and identically distributed sample from $P_X$ processed by both encoders, the sample disagreement rate estimates the deployment disagreement probability without bias and supports a binomial upper confidence bound. Given the stored accuracy on $P$, this bound yields an interval for transported accuracy. Determining the direction of change generally requires labels on the disagreement set.

\section{Related work}\label{sec:related}

\paragraph{Compatible representations and model updates.} Backward-compatible training constrains the new encoder to produce embeddings comparable with the old ones \citep{shen2020towards,meng2021,hu2022,biondi2024stationary,pan2023advbct}. Other work prepares for future updates during original model training \citep{ramanujan2022}, adapts stored gallery features \citep{iscen2020feature,jaeckle2023fastfill}, or learns backward projections for continual learning and cross-modal retrieval \citep{gu2023backward,jang2025xbt}. Retrieval adapters can align already trained embeddings from pairs \citep{vejendla2025drift,yoon2025converter}. Research on prediction updates studies regressions on inputs previously classified correctly \citep{srivastava2020empirical,yan2021positive,trauble2021backward}. Here the encoders and original classifier are fixed, and the target is the stored score function.

\paragraph{Stitching, translation and similarity.} Model stitching measures the interchangeability of intermediate representations after a learned transformation \citep{lenc2015equivalence,bansal2021stitching,csiszarik2021similarity}. Relative representations use similarities to paired inputs as coordinates \citep{moschella2023relative}, and latent translation estimates maps between the original coordinates \citep{maiorca2023latent}. Backward ridge composition is one such map followed by a fixed readout. Representation similarity and shared invariances characterize properties of the representations \citep{kornblith2019similarity,nanda2022shared}. Our analysis specifies the directions relevant to a particular stored score function.

\paragraph{Evaluation with limited labels.} Accuracy estimates from unlabeled inputs depend on assumptions linking confidence or agreement to correctness \citep{garg2022atc,jiang2022disagreement,baek2022agreement}. Comparing models through labels on disagreements uses the same support restriction as \cref{cor:band} \citep{sawade2012active,balachandran2026pay}. Active testing, prediction-powered inference and active statistical inference provide related approaches for allocating labels or using predictions to improve statistical efficiency \citep{kossen2021active,angelopoulos2023ppi,zrnic2024active}.

\section{Limitations}\label{sec:limitations}

The exact result assumes linearity on the paired span. The main evaluation uses static image embeddings, linear stored classifiers, and a single encoder update at a time. Our exploratory studies of nonlinear classifiers and text embeddings offer limited evidence beyond this setting (\cref{app:bounds}). The main comparisons use matched sampling. The shift study shows that accuracy can deteriorate when the fitting pairs cover different inputs. Performance for a new encoder pair depends on the classifier and how well the pairs cover deployment inputs.

\section{Conclusion}\label{sec:conclusion}

For a linear update on the paired span, exact preservation depends on whether the update collapses a direction that changes the stored scores. On the evaluated vision tasks, direct regression improves agreement over Procrustes with a compact classifier, and kernel regression attains higher mean accuracy by retaining the pairs. The distribution of those pairs affects both estimators. Disagreement on representative deployment inputs bounds the possible change in accuracy.

%% file: figures/f1_concept.tex
\begin{tikzpicture}[x=1cm,y=1cm,>=Stealth,font=\small,
  box/.style={draw=black!35,fill=white,rounded corners=2pt,minimum height=10mm,align=center,inner sep=3pt},
  old/.style={box,draw=cIndigo,fill=cIndigo!7},
  new/.style={box,draw=cBlue!80!black,fill=cBlue!9},
  fitted/.style={box,draw=cGreen!55!black,fill=cGreen!13},
  arrow/.style={->,line width=.65pt,draw=black!70},
  title/.style={font=\small\bfseries,anchor=west,inner sep=0pt},
  note/.style={font=\small,align=center,text=black!80}]
\fill[black!3,rounded corners=3pt] (0,-2.20) rectangle (16,0);
\node[title] at (.25,-.30) {(a) Original training};
\node[box,text width=20mm] (x) at (1.50,-1.04) {Input $x$};
\node[old,text width=29mm] (f0) at (5.10,-1.04) {Original encoder\\$f_0$};
\node[old,text width=33mm] (train) at (10.20,-1.04) {Fit classifier};
\node[old,text width=24mm] (store) at (14.50,-1.04) {Stored\\$G_0,\mu_0$};
\draw[arrow] (x) -- (f0);
\draw[arrow] (f0) -- node[above,note] {$z_0$} (train);
\draw[arrow] (train) -- (store);
\node[box,minimum height=5mm,text width=20mm,inner sep=2pt] (y) at (5.10,-1.87) {Label $y$};
\draw[arrow] (y.east) -| (train.south);

\fill[cBlue!4,rounded corners=3pt] (0,-6.53) rectangle (16,-2.40);
\node[title] at (.25,-2.70) {(b) Migration using paired, unlabeled inputs};
\node[box,text width=20mm] (pair) at (1.50,-4.47) {Same input\\$x_i$};
\node[old,text width=25mm] (oldenc) at (4.90,-3.72) {Original encoder\\$f_0$};
\node[new,text width=25mm] (newenc) at (4.90,-5.47) {Replacement\\encoder $f_1$};
\draw[arrow] (pair.east) -- ++(.35,0) |- (oldenc.west);
\draw[arrow] (pair.east) -- ++(.35,0) |- (newenc.west);
\node[old,text width=29mm] (head0) at (9.10,-3.72) {Stored classifier\\$G_0,\mu_0$};
\draw[arrow] (oldenc) -- node[above,note] {$z_{0i}$} (head0);
\node[old,text width=25mm] (score) at (13.80,-3.72) {Target scores\\$s_0(x_i)$};
\draw[arrow] (head0) -- (score);
\node[new,text width=29mm] (embedding) at (9.10,-5.47) {New embedding\\$z_{1i}$};
\draw[arrow] (newenc) -- (embedding);
\node[fitted,text width=25mm] (fit) at (13.80,-5.47) {Fit transported\\classifier $h_1$};
\draw[arrow] (embedding) -- (fit);
\draw[arrow] (score) -- (fit);

\fill[cGreen!7,rounded corners=3pt] (0,-8.62) rectangle (16,-6.73);
\node[title] at (.25,-7.03) {(c) Deployment on the replacement encoder};
\node[box,text width=20mm] (input) at (1.50,-7.91) {New input $x$};
\node[new,text width=29mm] (enc) at (5.10,-7.91) {Replacement\\encoder $f_1$};
\node[fitted,text width=33mm] (classifier) at (10.20,-7.91) {Transported classifier\\$h_1$};
\node[box,text width=24mm] (prediction) at (14.50,-7.91) {Prediction\\$h_1(x)$};
\draw[arrow] (input) -- (enc);
\draw[arrow] (enc) -- node[above,note] {$z_1$} (classifier);
\draw[arrow] (classifier) -- (prediction);
\end{tikzpicture}

%% file: figures/score_geometry.tex
\begin{tikzpicture}[x=1cm,y=1cm,>=Stealth,font=\small,
  axis/.style={->,draw=black!60,line width=.55pt},
  projection/.style={->,draw=cBlue!75!black,densely dashed,line width=.7pt},
  heading/.style={font=\small\bfseries,anchor=west,inner sep=0pt},
  pointlabel/.style={anchor=east,inner sep=0pt}]
\foreach \geomOffset/\geomPanel/\geomScore/\geomLowScore/\geomVerdict/\geomColor in {
  0/a/{s(z)=z^{(1)}}/1/{Same output score}/{cGreen!50!black},
  8.24/b/{s(z)=z^{(2)}}/{-1}/{Conflicting output scores}/{cPink!75!black}} {
  \begin{scope}[xshift=\geomOffset cm]
    \fill[black!3,rounded corners=3pt] (0,-3.83) rectangle (7.76,0);
    \node[heading] at (.24,-.30) {(\geomPanel) Stored score $\geomScore$};

    \draw[axis] (.40,-2.13) -- (3.42,-2.13) node[right,inner sep=2pt] {$z^{(1)}$};
    \draw[axis] (.98,-3.08) -- (.98,-.90);
    \node[pointlabel] at (.86,-.94) {$z^{(2)}$};
    \draw[black!42,densely dashed] (2.10,-3.06) -- (2.10,-1.02);
    \draw[axis] (4.33,-2.13) -- (7.14,-2.13) node[right,inner sep=2pt] {$Az$};
    \draw[projection] (2.10,-1.33) to[bend left=9] (5.83,-2.13);
    \draw[projection] (2.10,-2.91) to[bend right=9] (5.83,-2.13);

    \fill[cIndigo] (2.10,-1.33) circle (2.8pt);
    \draw[cIndigo,fill=white,line width=.9pt] (2.10,-2.91) circle (2.8pt);
    \node[pointlabel] at (1.86,-1.33) {$v$};
    \node[pointlabel] at (1.86,-2.91) {$u$};

    \fill[cBlue!80!black] (5.83,-2.13) circle (3.2pt);
    \node at (5.83,-1.12) {$s(v)=1,\quad s(u)=\geomLowScore$};
    \node[text=cBlue!55!black] at (5.83,-2.75) {$Au=Av=1$};
    \node[font=\small\bfseries,text=\geomColor] at (3.88,-3.52) {\geomVerdict};
  \end{scope}
}
\end{tikzpicture}

%% file: tab_routes.tex
\small\begin{tabularx}{\linewidth}{@{}Xcccc l@{}}
\toprule
 & & Paired mean & \multicolumn{2}{c}{As deployed} & \\
\cmidrule(lr){3-3}\cmidrule(lr){4-5}
Method & New labels & Accuracy & Accuracy & Agreement & Principal state \\
\midrule
Stored classifier & -- & 0.804 & 0.804 & 1 & -- \\
\midrule
Procrustes transport & 0 & 0.709 & 0.709 & 0.704 & $d_1\times k$ coefficients \\
Direct score regression & 0 & 0.766 & 0.766 & 0.766 & $d_1\times k$ coefficients \\
Backward ridge composition & 0 & 0.767 & 0.766 & 0.767 & $d_1\times k$ coefficients \\
Nearest-neighbor scores & 0 & 0.717 & 0.717 & 0.707 & $n$ paired examples \\
Kernel score regression & 0 & 0.787 & 0.787 & 0.785 & $n$ paired examples \\
\midrule
Supervised refit & $n$ & 0.806 & 0.806 & 0.744 & $d_1\times k$ coefficients \\
\bottomrule
\end{tabularx}

%% file: appendix.tex
\section{Proofs}\label{app:proofs}

\paragraph{Proof of \cref{thm:factor}.}
\emph{(i)$\Rightarrow$(ii).} If $z\in S$ and $Az=0$, then $G_0^\top z=G_1^\top Az=0$.

\emph{(ii)$\Rightarrow$(i).} For $w\in A(S)$ define $\ell(w)=G_0^\top z$ for any $z\in S$ with $Az=w$. Two such preimages differ by an element of $\ker(A|_S)$, so $\ell$ is well defined by (ii). It is linear because $A|_S$ and $G_0^\top|_S$ are linear. Extend $\ell$ to $\R^{d_1}$ by composing with the orthogonal projection onto $A(S)$. The matrix of the extension is $G_1^\top$, and $G_1^\top Az=\ell(Az)=G_0^\top z$ for every $z\in S$.

\emph{(ii)$\Leftrightarrow$(iii).} The sets of points of $S$ with a common image are the cosets of $\ker(A|_S)$. The score map is constant on every coset exactly when it vanishes on $\ker(A|_S)$.

\emph{(i)$\Leftrightarrow$(iv).} The rows of $X_0$ span $S$, so (i) holds on $S$ exactly when $X_0A^\top G_1=X_0G_0$. Using $X_1=X_0A^\top$, this is the linear system $X_1G_1=X_0G_0$. The system has a solution exactly when every column of $X_0G_0$ belongs to $\col(X_1)$. \hfill$\square$

\begin{corollary}[Preservation over classes of score maps]\label{cor:columnwise}
Every linear score map on $S$ can be preserved exactly if and only if $A|_S$ is injective. For a given $G_0$, score preservation holds exactly when every column of $P_SG_0$ is orthogonal to $\ker(A|_S)$.
\end{corollary}

\begin{proof}
If $A|_S$ is injective, condition (ii) of \cref{thm:factor} holds for every $G_0$. Otherwise, placing a nonzero vector $u\in\ker(A|_S)$ in any column of $G_0$ violates (ii). Since $G_0^\top u=(P_SG_0)^\top u$ for $u\in S$, the claim for a given score map follows from the same condition.
\end{proof}

\begin{proposition}[Identifiability of a linear update]\label{prop:rect}
Let the admissible updates be all of $\R^{d_1\times d_0}$ and observe $(X_0,X_0A^\top)$. The maps consistent with the observations are exactly $\{A+H(I-P_S):H\in\R^{d_1\times d_0}\}$. The restriction $A|_T$ to a subspace $T\subseteq\R^{d_0}$ is determined by the observations if and only if $T\subseteq S$.
\end{proposition}

\begin{proof}
A map $B$ is consistent exactly when $(B-A)P_S=0$, or equivalently $B-A=(B-A)(I-P_S)$. Every consistent $B$ agrees with $A$ on subspaces of $S$. If $u\in T$ has $v=(I-P_S)u\neq0$, choose any $w\neq0$ and set $B=A+wv^\top(I-P_S)/\|v\|^2$. Then $B$ is consistent and $Bu-Au=w$, so $A|_T$ is not identified.
\end{proof}

\begin{proposition}[Uniqueness of transported scores on the covered subspace]\label{prop:head}
If condition (iv) of \cref{thm:factor} holds, the solutions of $X_1G_1=X_0G_0$ are $G_1^\star+N$ with $X_1N=0$, for any particular solution $G_1^\star$. They assign the same scores on $\row(X_1)=A(S)$ when the offset is fixed. If the centered update is linear on $S$, they recover the stored scores for inputs whose centered original embeddings lie in $S$.
\end{proposition}

\begin{proof}
For $w=X_1^\top c\in\row(X_1)$, $N^\top w=(X_1N)^\top c=0$. For $z=X_0^\top c\in S$, linearity gives $Az=X_1^\top c$ and $G_1^\top Az=G_1^\top X_1^\top c=G_0^\top X_0^\top c=G_0^\top z$. Adding the stored offset to both sides gives equality of the deployed scores.
\end{proof}

\paragraph{Excess feature dimension.} Centering puts the columns of $X_1$ and $X_0G_0$ in the orthogonal complement of the all-ones vector. If $\operatorname{rank}(X_1)=n-1$, the columns of $X_1$ span that entire complement and (iv) holds for every $G_0$. This rank is generic for centered data when $n-1\leq d_1$. Rank-deficient features can violate (iv) in that regime.

\paragraph{Proof of \cref{prop:backward}.} The normal equations give $\widehat B=(X_1^\top X_1+\gamma I)^{-1}X_1^\top X_0$. Multiplying by $G_0$ on the right gives the solution in \cref{eq:direct}. \hfill$\square$

In the comparisons, a nominal penalty $\lambda$ corresponds to $\gamma=\lambda\tr(X_1^\top X_1)/\min(n,d_1)$ for direct regression and $\gamma=\lambda\tr(X_1^\top X_1)/d_1$ for backward regression. Equal nominal penalties therefore imply equal effective penalties when $n\geq d_1$. When $d_1>n$, the direct penalty is $d_1/n$ times the backward penalty at a fixed $\lambda$.

\paragraph{Proof of \cref{prop:procrustes}.} The nonzero singular values of $UV^\top$ are all one. The pseudoinverse of $VU^\top$ interchanges $U$ and $V$ and reciprocates these singular values, giving $(\widehat A^\top)^+=UV^\top$. For an unconstrained forward map with thin decomposition $\widehat A=U\Sigma V^\top$, the analogous expression is $U\Sigma^+V^\top G_0$. Each retained nonzero singular value contributes its reciprocal. \hfill$\square$

\paragraph{Proof of \cref{prop:nonid}.} Let $a$ and $d$ be the probabilities of the agreement and disagreement sets and let $m=\min(a,d)>0$. In a first distribution, label each agreeing input with the common prediction and each disagreeing input with a class outside the two predictions. Both classifiers have accuracy $a$. In a second distribution, change the label to another class with probability $m/a$ on agreement, and to the stored prediction with probability $m/d$ on disagreement. These probabilities apply conditional on the input, including when its distribution has atoms. The stored classifier loses and gains accuracy $m$. The transported classifier loses $m$. Both distributions have the same inputs and predictions. \hfill$\square$

\paragraph{Proof of \cref{cor:band}.} Let $C_j$ be the event that $h_j$ is correct and $D$ the event of disagreement. The correctness indicators coincide on $D^c$, hence
\[
\Acc(h_1)-\Acc(h_0)=\Pr(C_1\cap D)-\Pr(C_0\cap D)\in[-\Pr(D),\Pr(D)].
\]
On $D$, setting the label to the transported prediction attains $+\Pr(D)$ and setting it to the stored prediction attains $-\Pr(D)$. Labels on $D^c$ can be arbitrary. \hfill$\square$

\section{Constructed examples}\label{app:witnesses}

The examples in \cref{tab:witnesses} use linear maps with a fixed origin. We compute the paired span in the original coordinates and linear CKA after centering the pairs. In A, the pairs span the original space and the identified update collapses a direction the classifier uses. In B, the update is identified on a proper subspace containing every direction the classifier uses. The scores are recovered despite low CKA in C and lost despite high CKA in D.

\begin{table}[!htbp]
\centering
\caption{Identification of the update, similarity of the paired embeddings, and exact score preservation in constructed linear examples. The fraction $\eta$ measures the classifier's weight in collapsed directions.}\label{tab:witnesses}
\input{tab_witnesses}
\end{table}

\section{Finite-sample risk of direct score regression}\label{app:risk}

Let $X\in\R^{n\times d_1}$ contain the centered replacement embeddings, and let $H=I_n-\mathbf{1}\mathbf{1}^\top/n$. Assume the centered score matrix $Y\in\R^{n\times k}$ satisfies $Y=XG_\star+HE$ for $G_\star\in\R^{d_1\times k}$. Conditional on $X$, the rows of $E\in\R^{n\times k}$ have zero mean, are uncorrelated, and have covariance $\sigma^2 I_k$. Fix $\gamma>0$ and write $R=(X^\top X+\gamma I_{d_1})^{-1}$. We evaluate the fitted linear component at a fixed, centered replacement embedding $v\in\R^{d_1}$. If $v$ is random, the same calculation applies when the stated residual moments hold conditional on both $X$ and $v$.

\begin{proposition}[Ridge risk at a fixed replacement embedding]\label{prop:risk}
The coefficient error is $\widehat G-G_\star=-\gamma RG_\star+RX^\top E$. The expected squared score error of the fitted linear component is
\[
\E\bigl[\|v^\top(\widehat G-G_\star)\|^2\mid X\bigr]
=\gamma^2\|v^\top RG_\star\|^2+k\sigma^2\,v^\top RX^\top XRv .
\]
\end{proposition}

\begin{proof}
Centering implies $X^\top H=X^\top$. Substituting $Y$ and using $RX^\top X=I_{d_1}-\gamma R$ gives the coefficient error. The cross term in the squared error has conditional mean zero. With $q=XRv$, the covariance assumption gives $\E[\|q^\top E\|^2\mid X]=k\sigma^2\|q\|^2$, which is the variance term.
\end{proof}

The two terms capture regularization bias and variance in the directions represented by $v$. If the conditional mean on the pairs has an additional term $HM$, with $M\in\R^{n\times k}$, the conditional bias for the linear component gains $v^\top R X^\top M$. Predicting the full conditional mean also requires accounting for its nonlinear term at $v$. The decomposition is for fixed regularization and squared score error. At prediction time, a perturbation $\delta$ preserves the top class whenever its score margin exceeds $2\|\delta\|_\infty$.

\section{Evaluation design}\label{app:protocol}

\Cref{tab:encoders,tab:design} specify the features and input collections. Images were converted to RGB, then resized, cropped and normalized using the evaluation transform specified for each weight variant. The pooled embedding precedes the original model's classification layer. Each image collection was subsampled where needed, then randomly divided into equally sized subsets for original classifier training, fitting, selection and testing.

\begin{table}[!htbp]
\centering
\caption{Encoder variants and public weight identifiers. Width is the dimension of the pooled embedding.}\label{tab:encoders}
\input{tab_encoders}
\end{table}

\begin{table}[!htbp]
\centering
\caption{Image collections and sample counts. The per-subset count applies to each of the four disjoint subsets used in the evaluation.}\label{tab:design}
\input{tab_design}
\end{table}

The stored classifier is fitted on centered original embeddings using one-versus-rest targets in $\{-1,1\}$. Its nominal ridge penalty is $10^{-2}$, scaled by the mean Gram eigenvalue. The fixed-budget supervised refit uses the same rule on labeled fitting inputs in the replacement space. Tunable label-free methods minimize relative score error on the selection pairs over the grids in \cref{tab:grids}. In Gaussian kernel regression, the radial basis function (RBF) exponent divides the negative squared distance by the median positive squared distance among replacement fitting embeddings. The kernel penalty is the nominal value times the number of fitting pairs.

\begin{table}[!htbp]
\centering
\caption{Candidate values for tunable methods. Fractions index retained dimensions or neighbors, depending on the estimator.}\label{tab:grids}
\input{tab_grids}
\end{table}

\paragraph{Scoring conventions.} The primary full-budget contrast compares $\argmax$ predictions from paired-mean-centered scores without the class offset. The two deployment columns in \cref{tab:routes} evaluate the same fixed predictions on the same updates. In these columns, the stored classifier uses its training mean and the transported scores include $b$. The supervised reference uses its own fitted scores. \Cref{fig:app-stats} gives the paired accuracy contrast when only the scoring offset is changed. The exploratory budget analysis uses deployment scoring for both metrics. The bound in \cref{sec:limits} applies to the predictions used to estimate disagreement.

\paragraph{Identical representations.} Two DINOv3 variants produce identical embeddings on the evaluated inputs. Updates between them were retained in the first evaluation as specified and excluded from the second. Removing those rows from the first evaluation leaves the comparison positive. \Cref{fig:app-stats} also summarizes sensitivity to the choice of comparator.

\section{Statistical analysis}\label{app:stats}

The primary statistic is the mean paired accuracy difference between direct score regression and Procrustes transport. The percentile interval is formed by resampling encoders and datasets, with the encoder identity shared between its original and replacement roles. If encoders $a,b$ have multiplicities $m_a,m_b$ and dataset $d$ has multiplicity $m_d$, each update from $a$ to $b$ on $d$ contributes with weight $m_am_bm_d$. This preserves dependence between comparisons involving the same encoders or datasets.

\begin{figure}[!tbp]
\centering
\includegraphics[width=\linewidth]{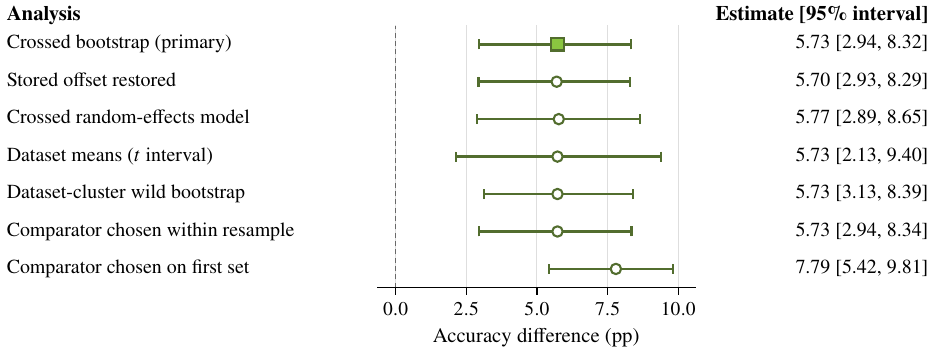}
\caption{Sensitivity of the mean accuracy difference between direct regression and Procrustes transport. Points and $95\%$ intervals are in percentage points (pp). The final row selects the comparator on the first dataset group and evaluates it on the second.}\label{fig:app-stats}
\end{figure}

\begin{figure}[!htb]
\centering
\includegraphics[width=\linewidth]{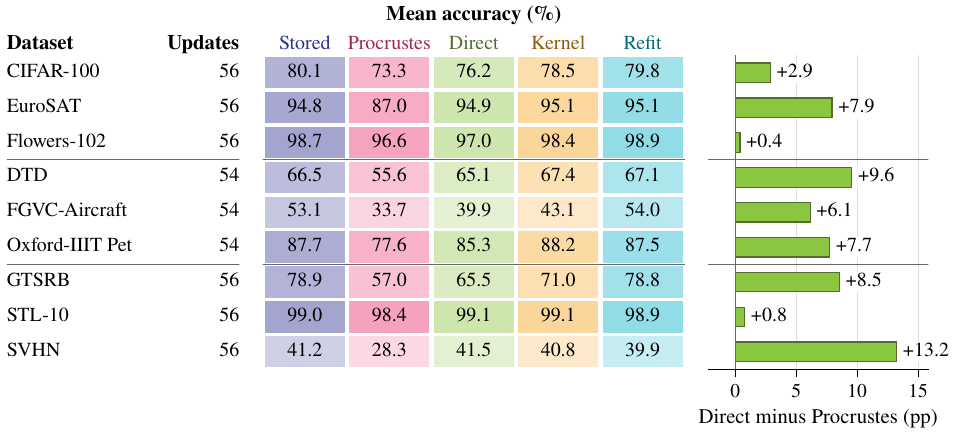}
\caption{Mean accuracy by dataset under paired-mean centering, with the direct-minus-Procrustes difference in percentage points (pp). Cell shading increases with accuracy within each method. Rules separate the evaluation sets. The first two sets share encoders, and the third uses different encoder families.}\label{fig:app-datasets}
\end{figure}

A crossed random-effects model and intervals based on dataset means support the same direction of effect (\cref{fig:app-stats}). The model includes intercepts for the original encoder, replacement encoder and dataset, with one variance estimate at the boundary. Leaving out an encoder or dataset or changing the data partition preserves the direction of the mean effect. Differences vary considerably across updates (\cref{fig:app-datasets,tab:lineages}).

\begin{table}[!htbp]
\centering
\caption{Mean paired accuracy differences using paired-mean scores. Direct regression versus Procrustes on the pooled main evaluation is the primary comparison. The better regularized inverse is the better of the truncated and Tikhonov-damped inverses on each update.}\label{tab:contrasts}
\input{tab_contrasts}
\end{table}

\section{Transport comparisons}\label{app:routes}

\begin{figure}[!tbp]
\centering
\includegraphics[width=\linewidth]{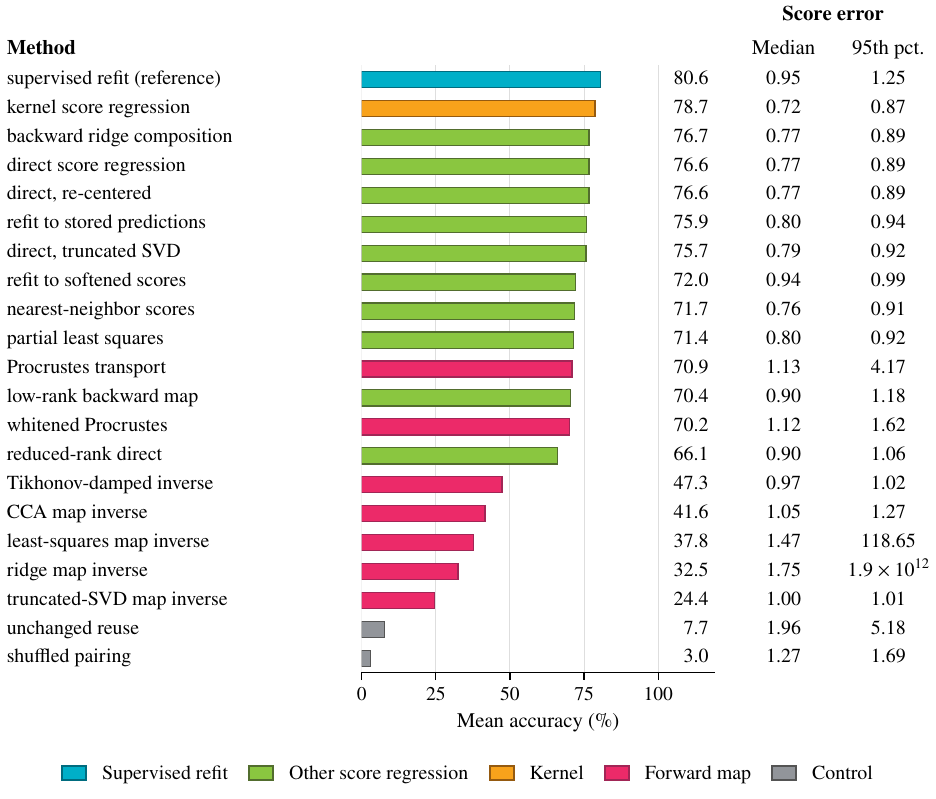}
\caption{Paired-mean accuracy and score error by method. Only the supervised refit uses new labels. Unchanged reuse applies to equal embedding dimensions. Score error is $\|\widehat S_1-S_0\|_F/\|S_0\|_F$ on held-out inputs, where $S_0$ and $\widehat S_1$ are the centered stored and transported scores.}\label{fig:app-allroutes}
\end{figure}

\Cref{fig:app-allroutes} compares the transport estimators and controls on the main evaluation. All tunable label-free estimators use the same number of candidate settings and select by score reconstruction. Direct regression outperforms forward-map inversion even among the better-conditioned updates and against regularized inverses. Descriptive comparisons by conditioning are given in \cref{tab:contrasts}.

\section{Label budget}\label{app:budget}

For each update, nested subsets drawn from the paired fitting and selection inputs define the sample budgets. We average across subset draws within each update before averaging across updates. The supervised reference fits one-versus-rest ridge scores on the same inputs using their labels. The transport estimators regress the stored scores and restore $b$ using the mean of the selected pairs. Penalties are chosen using the leave-one-out score residual with the centering, penalty scale and kernel bandwidth fixed within each subset. The kernel bandwidth follows the median distance heuristic.

\begin{table}[!htbp]
\centering
\caption{Accuracy, decision agreement and accuracy differences at equal sample counts ($\lbN$ updates). The accuracy differences are paired with $95\%$ bootstrap intervals.}\label{tab:budget}
\input{tab_budget}
\end{table}

\section{Representability across budgets}\label{app:exact}

At the smallest budget with $n>d_1$ updates, those updates all have the smallest replacement dimension. This makes it difficult to separate the effect of dimension from the association between the residual and accuracy. At the largest budget, \cref{tab:exact} reports accuracy for the $\rbFailN$ updates above the dimension cutoff whose residual exceeds the tolerance. \Cref{tab:routes} reports the full main evaluation separately.

\begin{table}[!htbp]
\centering
\caption{Top, outcomes of the representability test on the $\rbN$ updates in the first dataset group. Pass and fail counts are reported for $n>d_1$, with passes satisfying $\rho\leq\rbThresh$. The other column is a dimension category. Bottom, mean accuracy on the updates that fail at the largest budget.}\label{tab:exact}
\input{tab_exact}
\end{table}

\section{Paired-input shift}\label{app:shift}

We fix the number of pairs and vary their source. The matched condition draws from the deployment dataset. The class-prior condition changes the sampling frequencies within that dataset, and the class-subset condition retains half the classes. The remaining conditions use a related or unrelated dataset. Class labels define the sampling conditions and are withheld from transport. Accuracy retention is relative to the matched condition.

\begin{table}[!htbp]
\centering
\caption{Transport under shifts in the paired-input distribution at a fixed sample budget.}\label{tab:shift}
\input{tab_shift}
\end{table}

\section{Results by dataset and update lineage}\label{app:datasets}

\noindent\begin{minipage}[b]{\linewidth}
\centering
\captionsetup{type=table}
\caption{Accuracy differences between direct regression and Procrustes transport within related update lineages. Updates within a lineage are repeated measurements.}\label{tab:lineages}
\input{tab_lineages}
\end{minipage}

\section{Dependence on collapsed directions}\label{app:mechanism}

In the controlled linear study, we vary the fraction of the classifier's covered squared weight in the null space,
\[
\eta=\|P_{\ker(A|_S)}P_SG_0\|_F^2/\|P_SG_0\|_F^2.
\]
Within each update the paired geometry is fixed. Across constructions varying rank, conditioning and noise, greater weight in the null space is associated with larger score error. A factorial comparison varies the null-space fraction and target dimension separately. Within the chosen ranges, variation with the classifier at fixed dimension has a larger effect than variation with dimension at fixed classifier (\cref{tab:mechanism}).

\begin{table}[!htbp]
\centering
\caption{Score regression in the controlled linear updates. The spread is measured in relative score error over the levels of each factor at fixed values of the other.}\label{tab:mechanism}
\begin{tabular}{@{}lr@{}}
\toprule
Quantity & Value \\
\midrule
Spearman correlation of $\eta$ with error & $\alSpearman$ \\
Error at $\eta=0$ & $\alErrZero$ \\
Error at $\eta=1$ & $\alErrOne$ \\
Spread from varying $\eta$ at fixed dimension & $\cxEndpointSpread$ \\
Spread from varying dimension at fixed $\eta$ & $\cxCapacitySpread$ \\
\bottomrule
\end{tabular}
\end{table}

\begin{samepage}
\section{Exploratory limits to generalization}\label{app:bounds}

Exact score preservation requires equal stored scores whenever original embeddings share a replacement embedding, including for nonlinear classifiers. Our evidence beyond linear vision classifiers is exploratory. At full feature width, a two-layer classifier seldom improves materially on linear fitting, and one text update reverses the ordering observed in vision. The leverage diagnostic has lower area under the receiver operating characteristic curve (AUROC) on new encoders than on those used to develop it (\cref{tab:limits}).
\par\nopagebreak[4]\medskip
\noindent\begin{minipage}[b]{\linewidth}
\centering
\captionsetup{type=table}
\caption{Descriptive results for nonlinear classifiers, text encoders and label-free diagnostics.}\label{tab:limits}
\begin{tabular}{@{}lr@{}}
\toprule
Quantity & Value \\
\midrule
Material gains from nonlinear fitting (full width) & $\nlFullMat$ of $\nlFullN$ \\
Median accuracy gain from nonlinear fitting & $\nlFullGain$ \\
Text update directions with the same ordering as vision & $\lgDirPass$ of $\lgDirN$ \\
Leverage AUROC on the development encoders & $\natEndAuroc$ \\
Leverage AUROC on different encoders & $\blLeverage$ \\
\bottomrule
\end{tabular}
\end{minipage}\par
\end{samepage}

%% file: tab_witnesses.tex
\begin{tabular}{@{}lcccc@{}}
\toprule
& A & B & C & D \\
\midrule
update identified on deployment subspace & yes & no & yes & yes \\
linear CKA of paired examples & 1.000 & 1.000 & 0.375 & 1.000 \\
map-fit $R^2$ & 1.000 & 1.000 & 1.000 & 1.000 \\
\midrule
squared weight fraction in null space $\eta$ & 1.000 & 0.000 & 0.000 & 1.000 \\
representability residual $\rho$ & 1.000 & 0.000 & 0.000 & 0.997 \\
exact score preservation & no & yes & yes & no \\
\bottomrule
\end{tabular}

%% file: tab_encoders.tex
\small\begin{tabular}{@{}llr@{}}
\toprule
Model variant & \texttt{timm} weight identifier & Width \\
\midrule
\multicolumn{3}{@{}l}{\emph{Main evaluation}} \\
DINOv3 ViT-S/16 & \texttt{vit\_small\_patch16\_dinov3.lvd1689m} & 384 \\
DINOv3 ViT-B/16 & \texttt{vit\_base\_patch16\_dinov3.lvd1689m} & 768 \\
SigLIP ViT-B/16 & \texttt{vit\_base\_patch16\_siglip\_224.webli} & 768 \\
SigLIP 2 ViT-B/16 & \texttt{vit\_base\_patch16\_siglip\_224.v2\_webli} & 768 \\
PE-Core-L/14 & \texttt{vit\_pe\_core\_large\_patch14\_336.fb} & 1024 \\
EVA-02-B/16 CLIP & \texttt{eva02\_base\_patch16\_clip\_224.merged2b} & 768 \\
CLIP ConvNeXt-L & \texttt{convnext\_large\_mlp.clip\_laion2b\_augreg} & 1536 \\
DINOv3 ViT-B/16 (QKV bias) & \texttt{vit\_base\_patch16\_dinov3\_qkvb.lvd1689m} & 768 \\
\multicolumn{3}{@{}l}{\emph{Different encoder families}} \\
ViT-B/16 AugReg & \texttt{vit\_base\_patch16\_224.augreg2\_in21k\_ft\_in1k} & 768 \\
DeiT III-B/16 & \texttt{deit3\_base\_patch16\_224.fb\_in22k\_ft\_in1k} & 768 \\
BEiT-B/16 & \texttt{beit\_base\_patch16\_224.in22k\_ft\_in22k\_in1k} & 768 \\
Swin-B & \texttt{swin\_base\_patch4\_window7\_224.ms\_in22k\_ft\_in1k} & 1024 \\
ConvNeXt V2-B & \texttt{convnextv2\_base.fcmae\_ft\_in22k\_in1k} & 1024 \\
ResNet-50 & \texttt{resnet50.a1\_in1k} & 2048 \\
RegNetY-4GF & \texttt{regnety\_040.ra3\_in1k} & 1088 \\
EfficientNetV2-S & \texttt{efficientnetv2\_rw\_s.ra2\_in1k} & 1792 \\
\bottomrule
\end{tabular}

%% file: tab_design.tex
\small\begin{tabularx}{\linewidth}{@{}lXrr@{}}
\toprule
Dataset & Original collection or split & Images & Per subset \\
\midrule
CIFAR-100 & Test & 6,000 & 1,500 \\
EuroSAT & RGB collection & 6,000 & 1,500 \\
Flowers-102 & All images & 6,000 & 1,500 \\
DTD & Training & 1,880 & 470 \\
FGVC-Aircraft & Training and validation & 6,000 & 1,500 \\
Oxford-IIIT Pet & Training and validation & 3,680 & 920 \\
GTSRB & Training & 6,000 & 1,500 \\
STL-10 & Training & 5,000 & 1,250 \\
SVHN & Training & 6,000 & 1,500 \\
\bottomrule
\end{tabularx}

%% file: tab_grids.tex
\small\begin{tabularx}{\linewidth}{@{}Xl@{}}
\toprule
Quantity & Candidates \\
\midrule
Direct and backward ridge, forward ridge, Tikhonov, hard targets & 0.001, 0.01, 0.1, 1 \\
Kernel ridge penalty & 0.0001, 0.001, 0.01, 0.1 \\
Truncated singular-value energy & 0.9, 0.95, 0.99, 0.999 \\
CCA dimension fraction & 0.25, 0.5, 0.75, 1 \\
Reduced rank, low-rank map, partial least squares fractions & 0.1, 0.25, 0.5, 1 \\
Temperature for softened scores & 0.5, 1, 2, 4 \\
Neighbor count as a fraction of 32 & 0.125, 0.25, 0.5, 1 \\
\bottomrule
\end{tabularx}

%% file: tab_contrasts.tex
\small\begin{tabularx}{\linewidth}{@{}Xrcc@{}}
\toprule
Comparison & Updates & Difference & 95\% interval \\
\midrule
\multicolumn{4}{@{}l}{\emph{Direct regression minus Procrustes}} \\
Pooled main evaluation & 330 & $0.0573$ & $[0.0294, 0.0832]$ \\
First dataset group & 168 & $0.0373$ & $[0.0055, 0.0785]$ \\
Second dataset group & 162 & $0.0779$ & $[0.0542, 0.0981]$ \\
Different encoder families & 168 & $0.0753$ & $[0.0083, 0.1294]$ \\
\midrule
\multicolumn{4}{@{}l}{\emph{Other comparisons}} \\
Kernel minus direct regression & 330 & $0.0205$ & $[0.0107, 0.0295]$ \\
Direct minus backward ridge & 330 & $-0.0003$ & $[-0.0014, 0.0004]$ \\
Direct minus better regularized inverse & 330 & $0.2932$ & $[0.2030, 0.3900]$ \\
\quad Best-conditioned updates & 77 & $0.2529$ & $[0.1126, 0.3792]$ \\
\bottomrule
\end{tabularx}

%% file: tab_budget.tex
\small\setlength{\tabcolsep}{4pt}\begin{tabular}{@{}rcccccccc@{}}
\toprule
& \multicolumn{3}{c}{Accuracy} & \multicolumn{3}{c}{Agreement} & \multicolumn{2}{c}{Accuracy difference} \\
\cmidrule(lr){2-4}\cmidrule(lr){5-7}\cmidrule(l){8-9}
$m$ & Refit & Direct & Kernel & Refit & Direct & Kernel & Direct $-$ refit & Kernel $-$ refit \\
\midrule
10 & 0.183 & 0.169 & 0.146 & 0.179 & 0.169 & 0.146 & $-0.014$ $[-0.022, -0.007]$ & $-0.037$ $[-0.058, -0.018]$ \\
20 & 0.271 & 0.257 & 0.235 & 0.264 & 0.256 & 0.234 & $-0.014$ $[-0.023, -0.005]$ & $-0.036$ $[-0.052, -0.020]$ \\
50 & 0.412 & 0.403 & 0.397 & 0.399 & 0.402 & 0.396 & $-0.008$ $[-0.021, +0.003]$ & $-0.015$ $[-0.037, +0.005]$ \\
100 & 0.522 & 0.520 & 0.529 & 0.504 & 0.518 & 0.527 & $-0.003$ $[-0.018, +0.014]$ & $+0.007$ $[-0.021, +0.032]$ \\
200 & 0.627 & 0.616 & 0.651 & 0.602 & 0.615 & 0.649 & $-0.011$ $[-0.037, +0.026]$ & $+0.024$ $[-0.005, +0.054]$ \\
500 & 0.742 & 0.737 & 0.758 & 0.704 & 0.736 & 0.756 & $-0.005$ $[-0.030, +0.023]$ & $+0.017$ $[-0.011, +0.045]$ \\
1000 & 0.798 & 0.778 & 0.797 & 0.751 & 0.779 & 0.796 & $-0.020$ $[-0.049, +0.004]$ & $-0.001$ $[-0.031, +0.022]$ \\
1500 & 0.818 & 0.793 & 0.811 & 0.767 & 0.794 & 0.811 & $-0.026$ $[-0.060, +0.001]$ & $-0.007$ $[-0.035, +0.014]$ \\
\bottomrule
\end{tabular}

%% file: tab_exact.tex
\begin{tabular}{@{}rcccc@{}}
\toprule
Paired examples & $n\leq d_1$ & $n>d_1$ & Pass & Fail \\
\midrule
64 & 168 & 0 & 0 & 0 \\
256 & 168 & 0 & 0 & 0 \\
512 & 147 & 21 & 0 & 21 \\
1024 & 42 & 126 & 6 & 120 \\
1500 & 21 & 147 & 6 & 141 \\
\bottomrule
\end{tabular}

\par\medskip
\begin{tabular}{@{}rccc@{}}
\toprule
Failed updates & Direct & Kernel & Refit \\
\midrule
141 & 0.890 & 0.905 & 0.909 \\
\bottomrule
\end{tabular}

%% file: tab_shift.tex
\begin{tabular}{@{}lcccc@{}}
\toprule
paired examples drawn from & direct & Procrustes & retention & residual $\rho$ \\
\midrule
matched & 0.777 & 0.726 & 1.00 & 0.064 \\
class-prior shift & 0.378 & 0.365 & 0.49 & 0.043 \\
class-subset shift & 0.503 & 0.471 & 0.65 & 0.049 \\
related dataset & 0.104 & 0.072 & 0.13 & 0.052 \\
unrelated dataset & 0.079 & 0.054 & 0.10 & 0.053 \\
\bottomrule
\end{tabular}
\par\smallskip\small 750 pairs per update. 24 updates per condition.

%% file: tab_lineages.tex
\small\begin{tabular}{@{}lccccc@{}}
\toprule
lineage & updates & mean effect & median & fraction positive & range \\
\midrule
DINOv3 scale series & 36 & 0.027 & 0.021 & 0.72 & $[-0.011, 0.094]$ \\
DINOv3-L web to satellite & 6 & 0.112 & 0.102 & 1.00 & $[0.008, 0.255]$ \\
CLIP ConvNeXt base to fine-tuned & 6 & 0.065 & 0.056 & 1.00 & $[0.019, 0.142]$ \\
\bottomrule
\end{tabular}